\pdfoutput=1
\documentclass[conference]{IEEEtran}
\IEEEoverridecommandlockouts
\usepackage{iftex}
\ifXeTeX
  \usepackage{fontspec}
\fi
\usepackage{cite}
\usepackage{stfloats}
\usepackage{graphicx}
\usepackage{booktabs}
\usepackage{amsmath}
\usepackage{amssymb}
\usepackage{xcolor}
\usepackage{url}

\newcommand{\pending}[1]{\textbf{[PENDING: #1]}}
\newcommand{\method}[1]{\textsf{#1}}
\newcommand{\RF}{\method{Route-first}}
\newcommand{\GEO}{\method{Geometry}}
\newcommand{\FEAS}{\method{Feasibility}}
\newcommand{\FULL}{\method{Full}}
\newcommand{\term}[1]{\emph{#1}}
\IfFileExists{results_macros.tex}{

\newcommand{\resCIHighVsFeasibility}{$+$0.792}
\newcommand{\resCIHighVsGeometry}{$+$0.794}
\newcommand{\resCILowVsFeasibility}{$+$0.492}
\newcommand{\resCILowVsGeometry}{$+$0.561}
\newcommand{\resClaimVsFeasibility}{an improvement of at least the smallest effect of interest}
\newcommand{\resClaimVsGeometry}{an improvement of at least the smallest effect of interest}
\newcommand{\resCompletedFeasibility}{90}
\newcommand{\resCompletedGeometry}{45}
\newcommand{\resCompletedRouteFirst}{15}
\newcommand{\resCompletedSensing}{167}
\newcommand{\resDeltaVsFeasibility}{$+$0.642}
\newcommand{\resDeltaVsGeometry}{$+$0.678}

\newcommand{\resDisagreeBlocksGeometry}{168}

\newcommand{\resDisagreeFeasibility}{0.48}
\newcommand{\resDisagreeGeometry}{0.74}

\newcommand{\resExpandedFeasibility}{14\,216}
\newcommand{\resExpandedGeometry}{14\,884}

\newcommand{\resExpandedSensing}{16\,805}

\newcommand{\resFamilyVsGeometryCombined}{$+$0.583}
\newcommand{\resFamilyVsGeometryDocking}{$+$0.700}
\newcommand{\resFamilyVsGeometryWorkspace}{$+$0.750}

\newcommand{\resHierConvergedVsFeasibility}{143}
\newcommand{\resHierConvergedVsGeometry}{6}

\newcommand{\resHierRequestedVsGeometry}{400}
\newcommand{\resHolmPVsFeasibility}{$p < 0.001$}
\newcommand{\resHolmPVsGeometry}{$p < 0.001$}
\newcommand{\resInfraAttempts}{12}
\newcommand{\resInfraFailures}{0}
\newcommand{\resLatencyFeasibility}{34.1}
\newcommand{\resLatencyGeometry}{21.4}

\newcommand{\resLatencySensing}{45.7}
\newcommand{\resLaunchAttempts}{732}

\newcommand{\resLayoutsVsFeasibility}{40}
\newcommand{\resLayoutsVsGeometry}{60}

\newcommand{\resMCDrawsVsGeometry}{100\,000}

\newcommand{\resMCSEVsGeometry}{$1.0\times10^{-5}$}
\newcommand{\resNominalSiteTolerance}{0.03}

\newcommand{\resPlacementMaxSensing}{0.055}

\newcommand{\resPlacementMedianSensing}{0.018}

\newcommand{\resPlacementsBeyondSensing}{34}

\newcommand{\resPlacementsSensing}{336}
\newcommand{\resRateFeasibility}{0.50}
\newcommand{\resRateGeometry}{0.25}

\newcommand{\resRateRouteFirst}{0.08}
\newcommand{\resRateSensing}{0.93}

\newcommand{\resTimeCIHighVsFeasibility}{$-$50.0}
\newcommand{\resTimeCIHighVsGeometry}{$-$64.4}
\newcommand{\resTimeCILowVsFeasibility}{$-$81.0}
\newcommand{\resTimeCILowVsGeometry}{$-$92.3}
\newcommand{\resTimeDeltaVsFeasibility}{$-$66.0}
\newcommand{\resTimeDeltaVsGeometry}{$-$78.7}

\newcommand{\resTransitionFailuresFeasibility}{90}
\newcommand{\resTransitionFailuresGeometry}{90}

\newcommand{\resTransitionFailuresSensing}{0}
\newcommand{\resTransitionsBegunFeasibility}{270}
\newcommand{\resTransitionsBegunGeometry}{225}

\newcommand{\resTransitionsBegunSensing}{336}
\newcommand{\resTrials}{720}

\newcommand{\resTrialsGeometry}{180}

\newcommand{\resTrialsRouteFirst}{180}
\newcommand{\resTrialsSensing}{180}
}{}
\newcommand{\withresults}[2]{\ifdefined\resTrials #1\else #2\fi}
\IfFileExists{exploratory_macros.tex}{\newcommand{\prevLayouts}{300}
\newcommand{\prevTreatUnplanned}{18}
\newcommand{\prevGeomSited}{299}
\newcommand{\prevGeomRejected}{16}

\newcommand{\prevGeomTreatPlans}{5}
\newcommand{\prevGeomStages}{observability 16}
\newcommand{\prevGeomPct}{5.4\%}
\newcommand{\prevGeomCI}{[3.3\%, 8.5\%]}

\newcommand{\retryLayouts}{60}
\newcommand{\retryK}{20}

\newcommand{\retryPlannedOne}{5}
\newcommand{\retryPlannedK}{34}
\newcommand{\retryTreatPlanned}{56}
\newcommand{\retryBoth}{34}
\newcommand{\retrySameSite}{33}
\newcommand{\retryCostMedian}{1.00}
\newcommand{\realBuildings}{900}
\newcommand{\realWithMission}{737}
\newcommand{\realMissions}{2210}
\newcommand{\realErrors}{2}
\newcommand{\realNoTransition}{54}
\newcommand{\realTreatUnplanned}{210}
\newcommand{\realGeomFirstSited}{721}
\newcommand{\realGeomFirstRejected}{187}
\newcommand{\realGeomAllSited}{2156}

\newcommand{\realGeomTreatPlans}{346}

\newcommand{\realGeomStages}{verification maneuver 1, observability 556}
\newcommand{\realGeomFirstPct}{25.9\%}
\newcommand{\realGeomFirstCI}{[22.9\%, 29.3\%]}
\newcommand{\realGeomAllPct}{25.8\%}
\newcommand{\realGeomAllCI}{[23.8\%, 27.8\%]}

\newcommand{\realFeasStages}{observability 556}

}{}
\IfFileExists{mechanism_macros.tex}{
\newcommand{\resMechGeomFailures}{45}
\newcommand{\resMechGeomCount}{45}

\newcommand{\resMechGeomExceptionList}{none}

\newcommand{\resMechFeasFailures}{90}
\newcommand{\resMechFeasCount}{90}

\newcommand{\resMechFeasExceptionList}{none}

\newcommand{\resMechGeomSensFailures}{90}
\newcommand{\resMechGeomSensCount}{90}

}{}
\IfFileExists{infrastructure_macros.tex}{\newcommand{\resInfraBeforeMission}{8}
\newcommand{\resInfraDuringMission}{4}
\newcommand{\resInfraDuringThenCompleted}{1}

}{}
\newcommand{\taxsum}[2]{\the\numexpr\csname resTax#1Workspace#2\endcsname+\csname resTax#1Docking#2\endcsname+\csname resTax#1Combined#2\endcsname+\csname resTax#1Neutral#2\endcsname\relax}
\newcommand{\discardarg}[2][]{}
\newcommand{\macrosonly}[1]{%
  \begingroup
  \hfuzz=\maxdimen\renewenvironment{table}[1][]{\setbox0\vbox\bgroup\let\caption\discardarg\let\label\discardarg}{\egroup}%
  \let\newcommandorig\newcommand
  \def\newcommand##1##2{\expandafter\gdef\expandafter##1\expandafter{##2}}%
  \input{#1}%
  \endgroup}
\newcommand{\withprevalence}[2]{\ifdefined\prevLayouts #1\else #2\fi}
\newcommand{\withretry}[2]{\ifdefined\retryLayouts #1\else #2\fi}
\newcommand{\withreal}[2]{\ifdefined\realBuildings #1\else #2\fi}
\newcommand{\iffig}[2]{\IfFileExists{#1}{#2}{}}

\begin{document}

\title{Where Can a Modular Robot Change Shape?\\Joint Route, Morphology, and Site Selection\\under Transition Feasibility and Sensing Constraints}

\author{\IEEEauthorblockN{Rishan Checker}
\IEEEauthorblockA{Independent Researcher\\
rishanchecker@gmail.com}
\and
\IEEEauthorblockN{Liam Kenji Bray}
\IEEEauthorblockA{Independent Researcher\\
liambray\_@outlook.com}
\and
\IEEEauthorblockN{Nicholas Cheng}
\IEEEauthorblockA{Independent Researcher\\
nicholasicheng6@gmail.com}}

\maketitle

\begin{abstract}
Self-reconfigurable robots can change their body mid-task, which raises a question fixed-body robots never face: \emph{where can the robot physically change shape?} Our robot changes shape by detaching its wheeled modules, driving each to its new place, and re-docking it under a fixed external camera that gives the millimeter precision its own sensors cannot; it then turns and drives the new body briefly to confirm it is rigid. A spot where both bodies fit can still fail this change in three ways: a moving module hits an obstacle the 2D map does not show, the confirming maneuver swings the new body into an obstacle, or an obstacle hides a module from the camera so it cannot dock. We make the transformation site part of the plan. Our planner, \FULL, chooses route, body, and site together and allows a change only where four checks pass: the body fits, module paths are clear in 3D, the confirming maneuver is clear, and the camera will see every module. In simulation, we compare it with baselines that differ only in their checks: \emph{geometry-only} (body fit alone), \emph{feasibility-only} (all but the camera check), and \emph{route-first} (fixes the route before choosing a site). \withresults{In \resTrials{} missions analyzed by a plan fixed in advance, \FULL{} completed \resCompletedSensing{} of \resTrialsSensing, against \resCompletedFeasibility{} for feasibility-only, \resCompletedGeometry{} for geometry-only, and \resCompletedRouteFirst{} for route-first; it raised the completion rate by \resDeltaVsGeometry{} over geometry-only and, where the camera's view matters, by \resDeltaVsFeasibility{} over feasibility-only, with 95\% intervals entirely above the 0.18 gain set in advance as the smallest worth claiming. The baselines failed by the collisions and refused docks their skipped checks predict; none of \FULL's \resTransitionsBegunSensing{} transitions failed once begun. \withreal{In an exploratory, planner-only study of \realBuildings{} scanned buildings, with the camera placed by a fixed rule, the site a geometry-only planner picks fails the camera check in \realGeomFirstPct{} of first missions.}{}}{\pending{confirmatory data}}
\end{abstract}

\section{Introduction}

A modular robot that reconfigures mid-task can use a compact, stable body on open floor and a long, narrow one for a doorway. Choosing which body to use along a route is well studied~\cite{le2018htetro,cheng2019htetro,cheng2020htetro,pankert2022base,daudelin2018perception,jing2016smores,tu2026freesn}. \emph{Where} the change itself can happen is not, yet it can decide whether the mission succeeds.

A shape change is not instantaneous. On our robot, six wheeled modules (\term{pods}) detach from a central sensor core, each drives itself to its place in the new body, re-docks, and the assembled body then performs a short \term{verification maneuver}, turning in place each way and driving briefly forward and back, to confirm that it moves as one rigid unit. Each step needs room. Docking needs each pod's pose to within millimeters, beyond what the robot's lidar localization or short-range connector cameras give, so a fixed external camera, the \term{fiducial station}, measures each pod as it docks, but only along a clear line of sight (Sec.~\ref{sec:system}). We call the place where the robot changes shape the \term{site}, and use shape change, transition, and reconfiguration interchangeably. A site can therefore admit both bodies and still fail the change in three distinct ways (Fig.~\ref{fig:scene}):
\begin{itemize}
\item a relocating pod's path strikes an obstacle that the 2D navigation map cannot represent, such as a low shelf that the lidar, scanning a single plane 0.30\,m above the floor, passes over but a pod does not;
\item the verification maneuver sweeps the new body into an obstacle; or
\item an obstacle blocks the external camera's view of a moved pod, so its pose is too uncertain to dock.
\end{itemize}
 These hazards cluster exactly where a robot wants to change shape: because the compact body is faster, the cheapest plan transforms as late as possible, just before the door. Where the robot can change shape therefore depends on the route, and the best route depends on where it can change shape.

Our planner resolves this coupling: it searches over position, heading, and body together and admits a shape change only at a site that passes a four-check \term{transition test}: (i) the new body fits; (ii) every pod's path is clear in 3D; (iii) the verification maneuver is clear; and (iv) the external camera is predicted to see every moved pod well enough to dock. Each planner must complete a \term{mission}: drive from a start to a goal through a doorway that only the narrow body fits, within a deadline. To measure what each check is worth, we compare four planners that differ \emph{only} in how much of the test they apply, all executed by the same robot, sensors, and controllers:
\begin{itemize}
\item \textbf{\FULL}, our planner, applies all four checks;
\item \textbf{\FEAS} (feasibility-only) applies checks (i)--(iii) but not the camera check;
\item \textbf{\GEO} (geometry-only) applies only check (i), as a planner that treats a shape change as a switch between two shapes would;
\item \textbf{\RF} fixes the shortest route first and only then looks along it for a site that passes all four checks; it often finds none, because the shortest route rarely passes a site from which the long body can then turn toward the doorway.
\end{itemize}
Every planner is given the same declared 3D obstacles and station position; they differ only in whether they check them when choosing the site.

\iffig{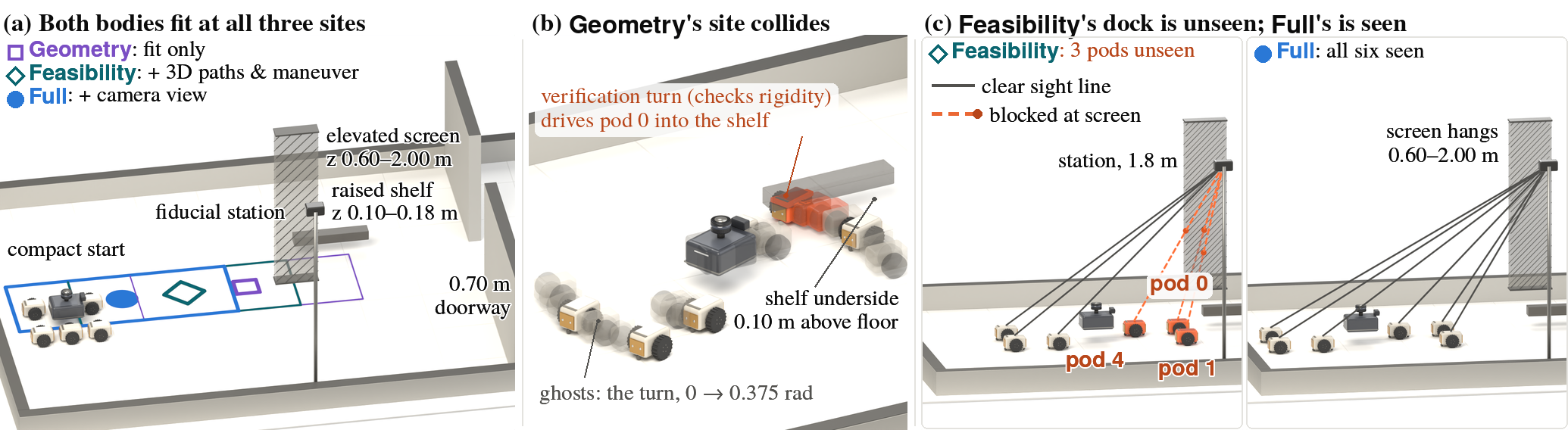}{%
\begin{figure*}[b]
  \centering
  \includegraphics[width=\textwidth]{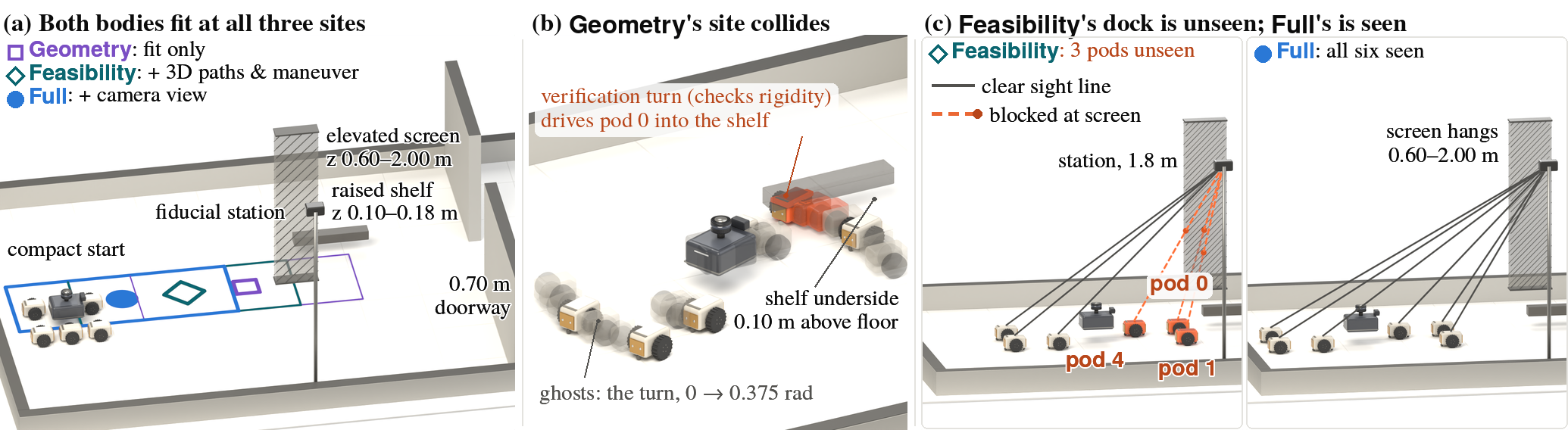}
  \caption{A site where both bodies fit can still fail the shape change. (a) In one generated room, \GEO, \FEAS, and \FULL{} each choose a site where the narrow body fits (ghost outlines). (b) At \GEO's site, the verification turn swings pod~0 into a low shelf that the 2D map does not show. (c) At \FEAS's site, a screen hanging above the robot blocks the fixed docking camera's view of three pods, so they cannot dock; at \FULL's site the camera sees all six. Rendered from the planners' output on the declared map, before any run (a pilot-study layout); Fig.~\ref{fig:results}c shows these failures in executed missions.}
  \label{fig:scene}
\end{figure*}}

This paper makes three contributions.
\begin{enumerate}
\item \textbf{The transformation site as a planning decision.} A planner that chooses route, body, and site together, and admits a shape change only where the module paths, the verification maneuver, and the camera's view of the dock all check out (Sec.~\ref{sec:method}).
\item \textbf{An exact ablation on a reconfiguring robot.} Four planners that differ only in which checks they apply drive one simulated robot that detaches, moves, and re-docks its modules and stops safely whenever its observed module connections (its \term{topology}) are inconsistent; outcome differences thus trace to where each planner transforms (Secs.~\ref{sec:system}--\ref{sec:design}).
\item \textbf{Evidence that each check matters.} In \withresults{\resTrials}{720} missions analyzed by a plan fixed in advance, \FULL{} completes \withresults{\resCompletedSensing{} of \resTrialsSensing}{most of its} missions, far more than \GEO, and than \FEAS{} where the camera's view matters; \GEO{} and \FEAS{} fail as their skipped checks predict, and no \FULL{} transition fails once begun (Sec.~\ref{sec:results}). Exploratory planner-only studies find camera-view hazards in \withreal{\realBuildings}{900} scanned real buildings too (Sec.~\ref{sec:prevalence}).
\end{enumerate}
Module re-docking and morphology-aware navigation are prior art; what is new is the transformation \emph{site} as a planning decision, and a measurement of what modeling it is worth.

\section{Related Work}

Joint search over pose and shape is established for reconfigurable tiling robots, by modified A*~\cite{le2018htetro}, graph search~\cite{cheng2019htetro}, and a genetic algorithm~\cite{cheng2020htetro}, but their shapes change in place, with no detached modules and no docking.

Pankert et al.\ drive and reconfigure a steerable base simultaneously~\cite{pankert2022base}, MIRRAX changes its wheel geometry for restricted spaces~\cite{cheah2023mirrax}, and Raghavan et al.\ change a legged-wheeled footprint along a route, noting that a narrow passage may leave no room to reconfigure~\cite{raghavan2022legged}. These robots have a fixed topology, and whether a change is feasible is a property of the controller rather than of the site.

Modular self-reconfigurable robots have long been able to detach, move, and re-attach modules~\cite{yim2007modular,murata2002mtran,sprowitz2014roombots}, and self-assembling robots dock autonomously using onboard sensing~\cite{gross2006swarmbot}; this work makes docking reliable but does not choose where it happens. Several systems choose configurations from the task or the environment. SMORES-EP maps task requirements to stored configurations and behaviors~\cite{jing2016smores}; Daudelin et al.\ select configurations from perceived properties of the environment~\cite{daudelin2018perception}, the closest architectural precedent; and FreeSN reconfigures autonomously with onboard sensing~\cite{tu2026freesn}. Module detachment, relocation, re-docking, and sensed topology are thus prior art; these systems, however, decide where to reconfigure from symbolic regions or stored behaviors, not by geometric search over sites.

Reconfiguration planners generate module motions along a supplied trajectory~\cite{yoshida2002reconfig} or toward a specified target~\cite{liu2019distributed}, controllers generalize across module graphs~\cite{whitman2023modular,liu2020qp}, and freeform connectors relax where modules attach~\cite{liang2020freebot}; in each, the target body or the route is an input, not a decision.

Searching over pose and body is multi-modal planning, whose modes connect only at transition configurations that must be found~\cite{hauser2010multimodal}, as in task-and-motion planning~\cite{garrett2021tamp}. We add no search machinery; we vary the transition test and measure each check's value on executed missions, running the costly checks only on reconfiguration edges, as lazy planners defer expensive edge checks~\cite{bohlin2000lazy}. Base-placement planning asks the closest analogous question, where to stand so that a task succeeds~\cite{stulp2012arplace}, and perception-aware planners choose routes for the estimate quality they yield~\cite{prentice2009brm,zhang2018perception}; we apply both ideas to where a dock happens.

\section{Robot and Transition Procedure}
\label{sec:system}

\iffig{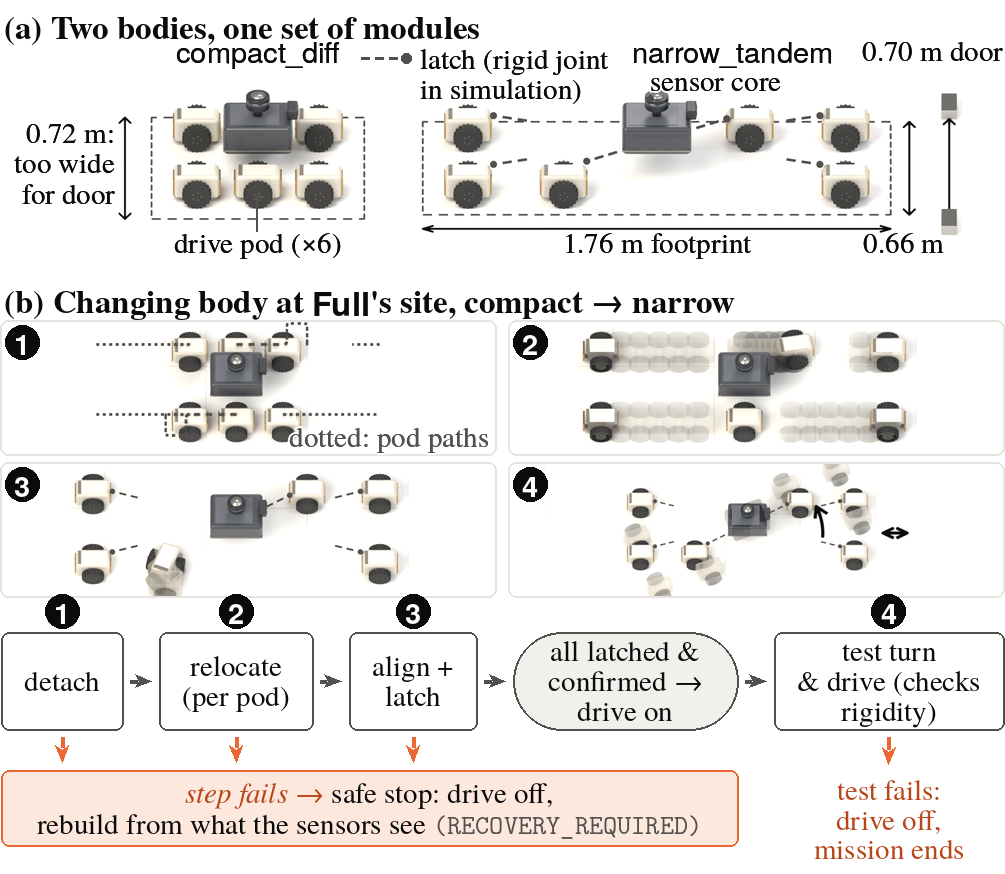}{%
\begin{figure}[t]
  \centering
  \includegraphics[width=\columnwidth]{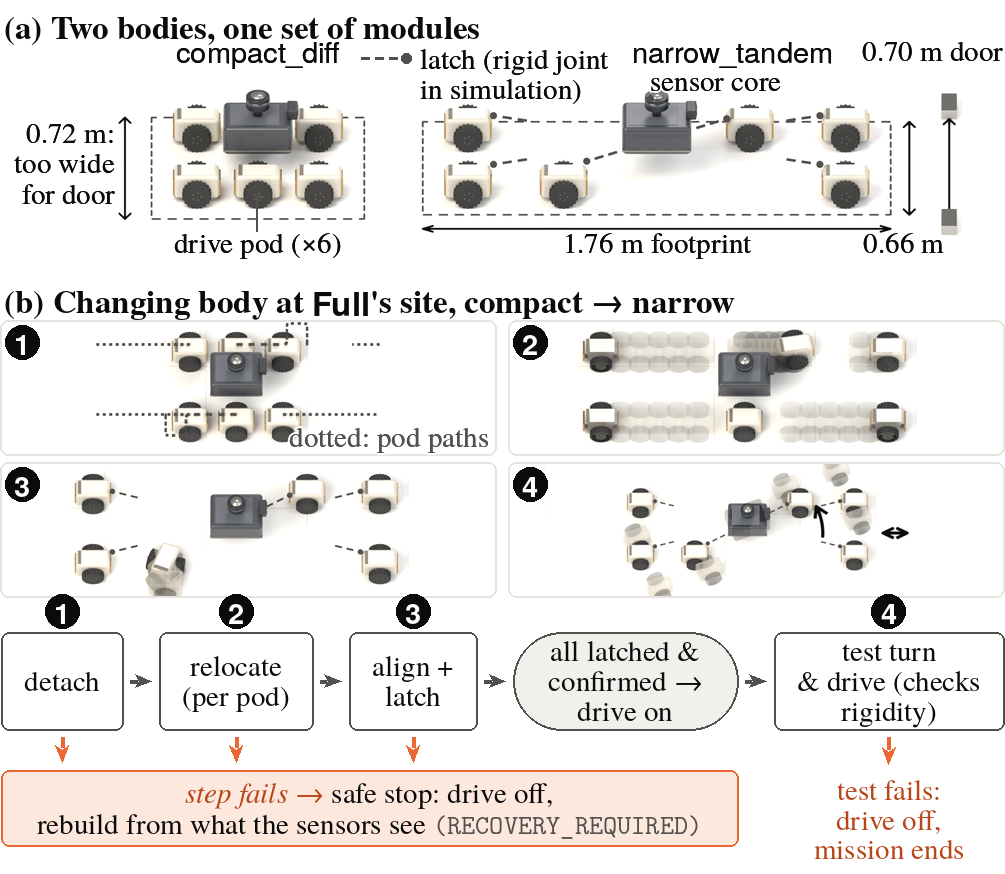}
  \caption{The robot and how it changes shape. (a) One sensor core and six self-driving pods form either body; only the narrow body fits the 0.70\,m door. (b) A compact-to-narrow change at \FULL's site: pods move one at a time and latch, the change is confirmed, and a test turn and drive checks that the new body is rigid. A failure while pods are moving stops the robot safely and can be recovered; a failed test after the change is committed ends the mission. Rendered from catalog geometry; surface detail illustrative.}
  \label{fig:bodies}
\end{figure}}

\subsection{Robot and bodies}
The robot is a sensor core ($0.26 \times 0.20 \times 0.12$\,m, 5.0\,kg) carrying six self-mobile differential-drive pods ($0.18 \times 0.175 \times 0.12$\,m, 2.1\,kg, wheel radius 0.055\,m), simulated in Gazebo under ROS~2 Jazzy and Nav2 (Fig.~\ref{fig:bodies}). A latch is modeled as a rigid, detachable joint between core and pod, so the pods of an assembled body need not touch one another. Detached, each pod drives on its own; assembled, one controller distributes a body velocity to all wheels. The wheels have bounded-effort actuation, vertical suspension, and wheel-attached anisotropic friction (1.2 rolling, 0.08 lateral), so an assembled body's rotation authority does not depend on its heading. We study two bodies. \method{compact\_diff} is a skid-steer assembly with a 0.72\,m-wide safety footprint. \method{narrow\_tandem} is 1.76\,m long and 0.66\,m wide, so it alone passes a 0.70\,m doorway. Neither is taller than 0.30\,m.

\subsection{Transition procedure}
Every step of a shape change needs free space at the site, so the site, not just the two end shapes, decides whether it succeeds; the \term{transition executor} runs it in stages. The robot first servos its core to the planned site (tolerance 0.03\,m, 0.05\,rad). Assembled drive is then inhibited, and each moved pod in turn, one at a time so that the core always rests on the pods still latched, \emph{detaches}, \emph{relocates} by driving along a declared path, \emph{aligns} using observations of its connector, and \emph{latches}. Once the \emph{observed} topology matches the target body, the change is committed and drive is re-enabled. The robot then performs the verification maneuver: it yaws in place at $\pm 0.25$\,rad/s for 1.5\,s each way and drives at $\pm 0.12$\,m/s for 1.0\,s. If the maneuver fails, drive is inhibited again and the mission ends, because the new body is already assembled and cannot be trusted to drive. Any partial or inconsistent topology during the change, such as a pod that failed to latch, sends execution to a safe-stop state, \texttt{RECOVERY\_REQUIRED}, with drive inhibited, which is left only by explicitly reconciling the topology to the one observed (Fig.~\ref{fig:bodies}). Connector capture is idealized within the catalog's tolerance (8\,mm, 3$^\circ$). Each transition's duration, energy, and failure probability are declared constants in the robot's \term{catalog}, the configuration file that defines its bodies and transitions.

\subsection{Sensing and uncertainty}
The pods carry no sensors; they only drive. All sensing is on the core: a planar lidar scanning 0.30\,m above the floor, an IMU, a depth camera, and four short-range connector cameras that track nearby pods. The robot localizes with AMCL (adaptive Monte Carlo localization, a lidar particle filter) and the simulator's noise-free odometry of the core, and this estimate is never exact: its error reached 0.10\,m in early engineering runs and about 0.08\,m once AMCL was matched to the lidar, so the robot arrives at a planned site only approximately. Docking needs far more precision, because a pod must meet its connector within 8\,mm and 3$^\circ$. We measure pose uncertainty by the trace of its covariance (two position variances in m$^2$ plus the yaw variance in rad$^2$). The connector cameras see every pod but only coarsely, with a trace of 0.04, above the executor's docking threshold of 0.015. A pod can therefore dock only when the fiducial station also sees it, which refines its pose to a trace of at most 0.0026, and the station sees a pod only along a clear line of sight within 8\,m. An \term{elevated screen}, whose underside is 0.60\,m above the floor and so above the robot and all its motions, can block that line of sight without obstructing driving. If a moved pod cannot be seen at the gate, the executor refuses to dock and the robot stops safely, but the mission is lost.

Uncertainty thus shapes planning in two ways. First, the planner must predict, from the map and the station's known position, whether the station will see each pod where it will dock, and must make that prediction hold not only at the planned site but wherever the robot may actually stop near it. Second, every motion checked at a site must keep a margin for the gap between the planned and the achieved pose.  The connector cameras look along the pods' own paths, inside the new body's footprint, so only the station's view depends on the site (an infrastructure assumption; Sec.~\ref{sec:limitations}). The same check applies to any docking sensor whose visibility can be predicted from the map.

\section{Planning Where to Change Shape}
\label{sec:method}

\subsection{Hybrid search over pose and body}
The planner runs weighted A* over hybrid states $s = (x, y, \theta, m)$: position $(x, y)$ on a 0.1\,m grid, heading $\theta$ in 8 bins, and body $m$. It returns the sequence of edges with the lowest total cost $\sum c$ (Eq.~\ref{eq:cost}); with weight 2.5, that total is within a factor 2.5 of the best plan on this grid. A \term{traversal edge} moves the robot in its current body; a \term{reconfiguration edge} keeps the pose and changes $m$. A rejected reconfiguration edge sends the search to try another site, not to give up (Fig.~\ref{fig:test}a). Each edge's cost $c$ trades time against energy and risk:
\begin{equation}
\label{eq:cost}
c = T + \lambda_E E + \lambda_R \bigl(-\log(1 - \rho)\bigr),
\end{equation}
where $T$ is the edge's duration, $E$ its mechanical energy, and $\rho$ the probability that a transition fails ($\rho = 0$ for traversal; for a reconfiguration edge, $T$, $E$, and $\rho$ are declared catalog values). Writing risk as $-\log(1-\rho)$ makes it additive: summing it over a plan corresponds to multiplying the success probabilities of its transitions. The weights $\lambda_E = 0.015$\,s/J and $\lambda_R = 20$\,s convert energy and risk into seconds; edges also pay a fixed penalty for crossing unmapped cells. Because $\rho$ is the same at every site, it does not influence where a transition happens; traversal cost does. The compact body is faster (0.9 against 0.65\,m/s), so minimizing $c$ makes every planner transform as late as possible, in the \term{staging area} just before the door. Traversal edges must be executable by the shared controllers: turns keep 0.10\,m of clearance (about the tracking and localization error seen in pilot runs), straight motions use the exact footprint so the 0.70\,m doorway stays passable, and all motions are forward-only, because no path-following controller reverses.

\iffig{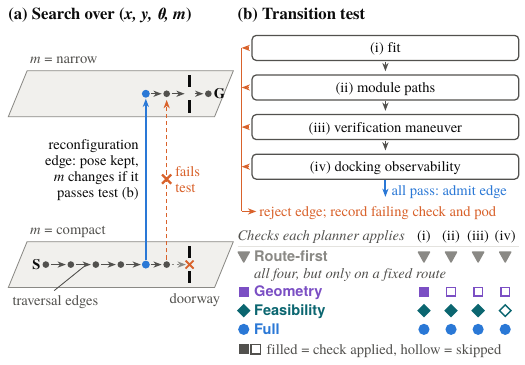}{%
\begin{figure}[t]
  \centering
  \includegraphics[width=\columnwidth]{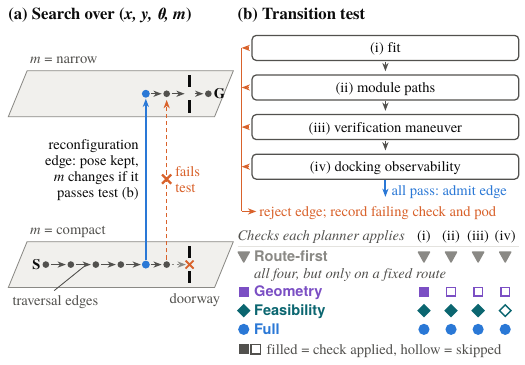}
  \caption{How the planner decides where to change shape. (a) The search drives within one layer per body and crosses between layers only by a reconfiguration edge (blue) that passes the transition test; a site that fails (\texttimes) sends it to try another. (b) The four checks, applied in order: (i) the new body fits; (ii) each pod's path is clear in 3D; (iii) the verification maneuver is clear; (iv) the docking camera will see every moved pod. A pod is one of the six self-driving modules. The table shows which checks each planner applies.}
  \label{fig:test}
\end{figure}}

\subsection{The transition test}
Write $\tau = (m \to m')$ for a transition from body $m$ to body $m'$, $s = (x, y, \theta, m)$ for the state in which it starts (its site), $\mathcal{O}$ for the declared 3D obstacles (axis-aligned boxes, including raised geometry absent from the 2D occupancy grid), and $P_\tau$ for the pods that $\tau$ moves. For a box set $B$ and a pose $q$, $B(q)$ denotes $B$ placed at $q$, and $\cap$ tests whether two solids overlap. Each check is a true/false predicate $\phi_j(s, \tau)$, evaluated in order (Fig.~\ref{fig:test}); the search adds the reconfiguration edge at $s$ only if every predicate its planner applies is true (Eq.~\ref{eq:admit}),.

\emph{(i) Fit.} $\phi_{\mathrm{fit}}(s, \tau)$, the first predicate, is true if a planar clearance disk of radius 1.0\,m about the site is free in the occupancy grid and the footprint of $m'$ fits there without overlapping occupied cells.

\emph{(ii) Module paths.} Each moved pod $k \in P_\tau$ follows a declared relocation path, sampled every 0.05\,s at times $t \in \mathcal{T}_\tau$, which gives its pose $q_k(t)$ in the world when the core sits at $s$; $B_k$ is the set of boxes enclosing its body and wheels. With $C$ the boxes of the core and of the pods not moving at time $t$, the check catches a pod striking a raised obstacle or the robot itself (Fig.~\ref{fig:modes}c):
\begin{equation}
\label{eq:path}
\phi_{\mathrm{path}}(s, \tau) \iff \forall k \in P_\tau,\ t \in \mathcal{T}_\tau:\ B_k\bigl(q_k(t)\bigr) \cap \bigl(\mathcal{O} \cup C\bigr) = \emptyset,
\end{equation}
together with checks that pods moving at the same time do not meet, that each pod stays supported on the floor, and that its final pose reaches its connector.

\emph{(iii) Verification maneuver.} Let $x_s(t)$ be the pose of the assembled new body at time $t$ of the maneuver, found by integrating the maneuver's commanded velocities from the site (the same values the executor commands, enforced by a test), $T_v = 5$\,s its duration, and $B_{m'} \oplus \delta$ the target body's boxes grown in the plane by $\delta = 0.07$\,m to cover site placement and part of the localization error:
\begin{equation}
\label{eq:verify}
\phi_{\mathrm{verify}}(s, \tau) \iff \forall t \in [0, T_v]:\ \bigl(B_{m'} \oplus \delta\bigr)\bigl(x_s(t)\bigr) \cap \mathcal{O} = \emptyset .
\end{equation}
In words: the new body, enlarged slightly to allow for placement error, must not touch any obstacle at any moment of the maneuver. A site must admit every motion performed there, not only the transformation. Eq.~\eqref{eq:verify} would have caught the collision of Fig.~\ref{fig:scene}b.

\emph{(iv) Docking observability.} This check predicts whether the station will be able to measure each pod precisely enough to dock (Sec.~\ref{sec:system}). The station at position $\mathbf{v}$ sees a point $\mathbf{p}$ if it is within range ($r_{\max} = 8$\,m) and the straight segment $[\mathbf{v}, \mathbf{p}]$ between them crosses no obstacle: $\mathrm{vis}(\mathbf{p}) \iff \|\mathbf{p}-\mathbf{v}\| \le r_{\max} \wedge [\mathbf{v}, \mathbf{p}] \cap \mathcal{O} = \emptyset$. A seen pod's covariance trace $\operatorname{tr}\Sigma$ grows with distance from the station; an unseen pod keeps the connector cameras' coarse $\operatorname{tr}\Sigma = 0.04$. Because the robot reaches a site only approximately, the planner shifts the core by each offset $\mathbf{e} \in \mathcal{D} = \{\mathbf{0}, \pm 0.08\,\hat{\mathbf{x}}, \pm 0.08\,\hat{\mathbf{y}}\}$ (0.08\,m along either axis, about the worst localization error measured), and lets $\mathbf{p}_{k,\mathbf{e}}$ and $\Sigma_{k,\mathbf{e}}$ be pod $k$'s docked position and predicted covariance for that placement:
\begin{equation}
\label{eq:obs}
\phi_{\mathrm{obs}} \iff \forall k \in P_\tau,\ \mathbf{e} \in \mathcal{D}:\ \mathrm{vis}(\mathbf{p}_{k,\mathbf{e}}) \wedge \operatorname{tr}\Sigma_{k,\mathbf{e}} \le \bar{\sigma},
\end{equation}
where the threshold $\bar{\sigma} = 0.015$ is the gate the executor applies before latching. In words: every moved pod must be seen, precisely enough, from every placement the robot might actually reach. Within $r_{\max}$ an observed pod's trace is at most 0.0026, so in practice $\phi_{\mathrm{obs}}$ is a visibility test at five placements. The prediction uses only priors: the station's declared pose, $\mathcal{O}$, and the transition geometry.

Applied to every cell of one start room (Fig.~\ref{fig:modes}a), the test leaves very few places to change shape: of the 1{,}248 cells it examines in this pilot layout, the narrow body fits in 235, and only 28 pass all four checks. Those 28 lie back from the door, away from the shelf and outside the screen's shadow, which is exactly where a planner that checks fit alone has no reason to go.

\subsection{Four planners as an ablation ladder}
\label{sec:ladder}
The four planners of the Introduction form the rungs of an \term{ablation ladder}, each rung adding checks to the one below (Figs.~\ref{fig:test}b and~\ref{fig:modes}). All four share motion primitives, mechanics, controllers, localization, maps, retry limits, and disturbances; the three \term{coupled} planners (\GEO, \FEAS, \FULL), which choose route, body, and site together, also share the search and cost model and differ only in which checks of the transition test they apply. In terms of the predicates, each coupled planner $M$ admits a reconfiguration edge if and only if
\begin{equation}
\label{eq:admit}
A_M(s, \tau) = \bigwedge_{j \in J_M} \phi_j(s, \tau),
\end{equation}
with $J_{\GEO} = \{\mathrm{fit}\}$, $J_{\FEAS} = \{\mathrm{fit}, \mathrm{path}, \mathrm{verify}\}$, and $J_{\FULL} = \{\mathrm{fit}, \mathrm{path}, \mathrm{verify}, \mathrm{obs}\}$; \RF{} applies $J_{\FULL}$ but only along its fixed route. In words, a planner allows a shape change only where every check on its list passes. Eq.~\eqref{eq:admit} makes the ablation exact: a skipped check never stops a planner from planning, it only lets the planner accept a site that the check would have rejected. \RF{} is a deliberately simple sequential baseline; Sec.~\ref{sec:prevalence} tests a stronger variant that replans its route. The two declared contrasts are \FULL{} against \GEO, the value of the whole physical and sensing test, and \FULL{} against \FEAS, the value of the observability check alone.

Fig.~\ref{fig:modes}b--e shows each planner's choice in that room. Because every planner wants to transform as late as possible, each walks its site toward the door until one of the checks it applies says no. \GEO{} checks only fit, so it transforms right beside the door (c): the body fits, but a pod's path runs too close to the shelf, the verification maneuver turns a pod into it, and the station cannot see two docked pods, three failures it cannot see coming. \FEAS{} also checks paths and the maneuver, so it steps back past the shelf (d), but its new site lies in the screen's shadow, where the station cannot see three pods; it will be refused at the dock. \FULL{} steps back once more (e), to the first site where the station sees every pod, and passes all four checks at the cost of a slightly longer drive in the slower body. \RF{} commits to the shortest route first; that route runs beside the shelf, and from the only sites on it that pass all four checks the long body would strike the shelf turning toward the door, so it finds no usable plan at all (b). Sec.~\ref{sec:results} shows the executed missions failing in exactly these ways.

\iffig{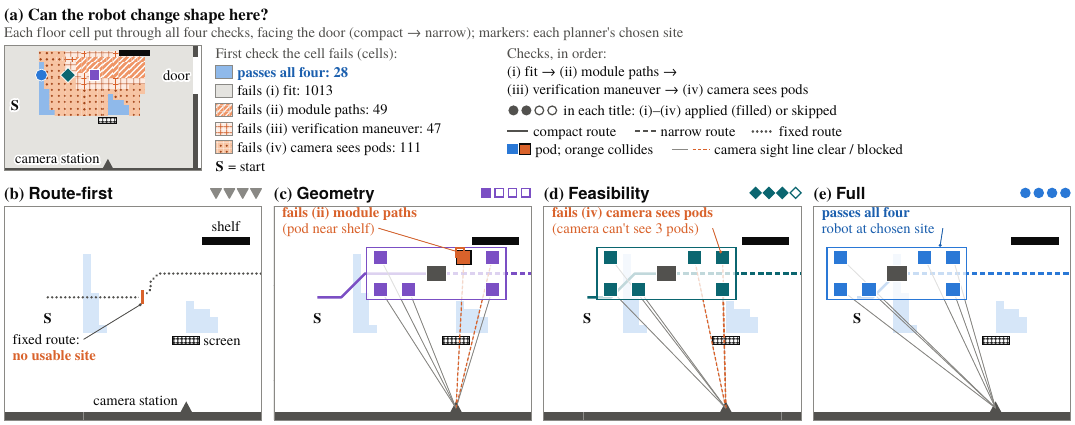}{%
\begin{figure*}[b]
  \centering
  \includegraphics[width=\textwidth]{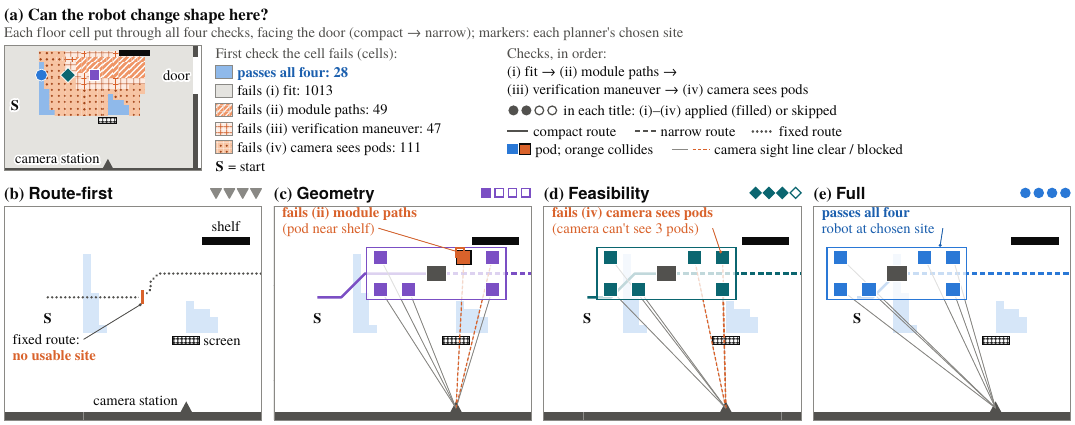}
  \caption{Only a few spots pass every check, and each simpler planner picks a spot that fails a check it skips. (a) Every floor cell of one start room, tested for a compact-to-narrow change facing the door and labeled by the first check it fails; only the blue cells pass all four. (b)--(e) Each planner's route (solid: compact body; dashed: narrow body), the robot at its chosen site, and the camera's sight lines. \GEO's site fails the path, maneuver, and camera checks it skips (its pod path comes within the planner's conservative margin of the shelf); \FEAS's fails only the camera check; \RF's fixed route admits no usable site. Planner output from the declared map, before any run (a pilot-study layout).}
  \label{fig:modes}
\end{figure*}}

\section{Experimental Design}
\label{sec:design}
Sec.~\ref{sec:method} predicts how each simpler planner fails; we now test those predictions on executed missions.

\subsection{Layouts}
Every layout is an arena split by one wall with a 0.70\,m doorway; the robot starts in a \term{start room}, where it must transform to reach the goal. Three \term{layout families} each place a different obstacle near the staging area, the part of the start room just before the door where every planner prefers to transform (Sec.~\ref{sec:method}):
\begin{itemize}
\item \emph{reconfiguration workspace}: raised 3D obstacles that constrain pod paths;
\item \emph{docking observability}: a station and screen whose view leaves part of the staging area in shadow;
\item \emph{combined constraints}: both.
\end{itemize}
We call the last two, where the station's view matters, the \term{sensing families}. Every fourth layout is a \term{neutral control} with walls and doorway only, in which all coupled planners should agree; we call the others \term{manipulated} layouts. Fig.~\ref{fig:layouts} shows one of each: every hazard moves exactly the planner that ignores it, and no planner moves without one.

The layout is the unit of sampling, so conclusions extend only as far as the generator, which draws arenas of 7.1--8.0 by 3.2--4.0\,m with randomized wall, doorway, start, goal, and staging-area geometry.

Before any trial, a \term{manipulation check} ran the planners on all 60 confirmatory layouts to confirm that the layouts separate them. \FULL's site differs from \GEO's in 41 of 45 manipulated layouts and from \FEAS's in 26 of 30, and all 15 neutral controls agree. Every exception is a layout that \FULL{} cannot plan; such layouts stay in the sample and are scored as failures of \FULL. \RF{} plans only \retryPlannedOne{} of the 60 layouts, neutral controls included. A trace on 60 tuning layouts outside the design shows why: its shortest route either passes no admissible site before the compact body reaches the doorway (22 layouts) or leaves every admissible site through a turn the long body cannot make (38). Its failures therefore measure the cost of fixing the route first, not the information it lacks.

\iffig{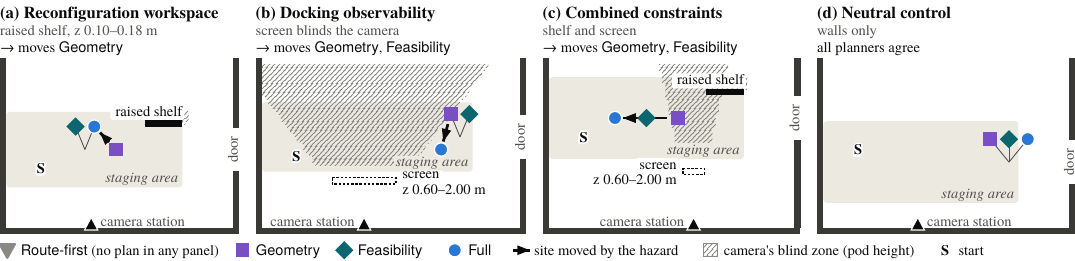}{%
\begin{figure*}[b]
  \centering
  \includegraphics[width=\textwidth]{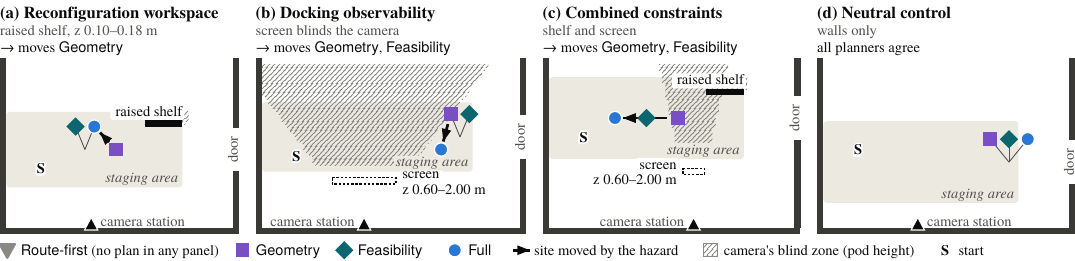}
  \caption{Each hazard moves exactly the planner that ignores it. One generated layout per family and a neutral control: (a) a raised shelf blocks pod paths and moves \GEO; (b) the station's blind zone behind the screen moves the planners without the camera check; (c) both; (d) with no hazard, all coupled planners agree. Arrows run from a displaced site to \FULL's. Planner output from the declared map, before any run.}
  \label{fig:layouts}
\end{figure*}}

\subsection{Trials, outcomes, and analysis}
Each of 60 layouts (20 per family) runs in three replicates under all four planners, for 720 trials. The planners of a layout--replicate block share deterministic random streams for world, sensing, friction, and faults; plant randomization draws ground friction in $[0.70, 1.10]$ and a spawn offset of $\pm 0.015$\,m and $\pm 0.035$\,rad, applied identically to Gazebo and to the localization prior. Planner order within a block is randomized, pilot seeds are disjoint from confirmatory ones, and the whole design is bound to a SHA-256 hash (\texttt{c939f126\ldots5734}) before any trial.

A mission is \term{completed} if the robot reaches the goal within a 300\,s simulated deadline with no collision, a valid observed topology, and no unrecovered fault. Each terminal record carries exactly one status, defined before pilot data. A planning failure counts as a mission failure and is never excluded or retried. A \emph{collision} is contact inferred by the \term{evaluator}, a separate process that reads simulator ground truth the robot never sees (clearance $\le 0$ between module poses and world geometry, debounced over 0.5\,s). \emph{Localization loss} is three consecutive 2\,Hz samples with planar error above 0.30\,m against simulator truth, or a navigator failure naming localization or a transform. The earlier of first contact and first loss names a robot failure; a \emph{timeout} is the deadline with no other status. The secondary outcome is deadline-penalized time, with failures scored at 300\,s.

The primary measure is how much more often \FULL{} completes than a baseline, room by room: for each layout, take the fraction of \FULL's missions that completed minus the baseline's, then average over layouts, so that each generated layout counts equally. With $Y_{\ell r}^{M} \in \{0, 1\}$ the completion of planner $M$ in replicate $r$ of layout $\ell$, and $\mathcal{L}$ the layouts compared (all 60 against \GEO; the 40 sensing-family layouts against \FEAS; both include neutral controls),
\begin{equation}
\label{eq:estimand}
\hat{\Delta} = \frac{1}{|\mathcal{L}|} \sum_{\ell \in \mathcal{L}} d_\ell, \qquad d_\ell = \frac{1}{3} \sum_{r=1}^{3} \bigl(Y_{\ell r}^{\FULL} - Y_{\ell r}^{M}\bigr).
\end{equation}
We report 95\% intervals from a bootstrap over whole layouts within family. The two-sided $p$ value comes from $N$ Monte Carlo sign flips of the layout differences, $\hat{\Delta}^{(b)} = |\mathcal{L}|^{-1} \sum_\ell \epsilon_\ell^{(b)} d_\ell$ with $\epsilon_\ell^{(b)} = \pm 1$: $p = \bigl(1 + \#\{b : |\hat{\Delta}^{(b)}| \ge |\hat{\Delta}|\}\bigr) / (N + 1)$, under the null hypothesis that each layout's difference is equally likely to have either sign. It is Holm-corrected across the two contrasts. In plain terms, intervals and $p$ values come from resampling or sign-flipping whole layouts, so they reflect variation between rooms, and Holm's correction accounts for testing two contrasts. An effect is claimed only when test and interval agree, and its size is worded by rules fixed before any confirmatory outcome was read. A paired hierarchical logistic sensitivity model and the secondary time outcome can change no claim.

In short, 60 layouts give at least 80\% power to detect the smallest gain worth claiming. That \term{smallest effect of interest} is 0.18 in completion probability for both contrasts, fixed before pilot data: the full test adds work to every query and forces reconfigurations a baseline would skip, which roughly one more completed mission in six must justify. A 144-trial pilot study, run before the main (confirmatory) study with separate seeds, supplied only nuisance parameters (no effect estimates) to a frozen power simulation requiring the 95\% Wilson lower bound on power to reach 80\% ($\alpha = 0.025$) in every cell of a grid of adverse assumptions; every pilot layout was all-or-nothing, so the layout logit SD fit ran to 5 (adverse 10). A first power model understated the average effect (as 0.04--0.08); once that was corrected, with effect, grid, and threshold unchanged, the all-family scope passed at 36 layouts and the sensing scope at 40, hence 60.

\section{Keeping the Comparison Fair}
\label{sec:integrity}
Five practices keep the shared execution layer from favoring any planner. First, before any pilot, the platform passed engineering gates, each with a committed audit and retained records. Signed motion of a detached pod and of the compact assembly passed 10 of 10 checks, assembled rotation and straight travel varying by only 0.6\% and 0.7\% across headings of 0$^\circ$, 45$^\circ$, and $\pm 90^\circ$. Each of 20 randomized round trips made both transitions, passed all 40 post-transition motion qualifications including all-pod rigidity, ended ready with no contact (minimum clearance 0.026--0.057\,m) in 163--193\,s, and kept the long body within 0.058\,m of its route. Seven fault types, injected six times each into the first transition (42 cases on three layouts), all ended with drive inhibited under a post-terminal motion stimulus, in \texttt{RECOVERY\_REQUIRED}, and were reconciled only to the observed topology.

Second, plans must be executed as they were checked, so every divergence found during development was traced against simulator truth and fixed for all four planners at once, on acceptance criteria committed beforehand. There were five: the 0.10\,m turn clearance of Sec.~\ref{sec:method}, after the long body swung into a shelf on loosely tracked turns; forward-only traversal, after planned reverse steps ran as unswept in-place turnarounds (largest narrow-body in-place turn 2.26--3.02\,rad before, at most 1.37\,rad after); a wheel allocation retuned after a friction repair, which had turned the narrow body at 2.00$\times$ its command (now 1.17$\times$); a finer obstacle raster with a 0.03\,m margin, after the controller aborted beside raised obstacles (32 trials beside the obstacle, no abort or contact); and vertex servoing, added after the narrow body crossed the door in only 4 of 20 short approaches (7 of 7 reproductions completed, against 2 of 7 before, nose within 0.036\,m of the door's centreline). Each acts on all four planners through shared models or controllers, and no fix changes what any planner knows. A planner rule forcing straight door approaches was rejected because it made \FULL{} unplannable in a third of manipulated layouts where both coupled baselines still planned. Likewise, $\delta$ is the largest sweep inflation that leaves headroom inside the 1.0\,m fit disk, because enlarging the disk instead removed the sensing contrast in an engineering layout.

Third, simulator truth reaches only the evaluator, never the robot, as a static test enforces over the autonomy packages; a telemetry audit rejects any record with dropped diagnostics, missing or unsynchronized truth, or stored errors that disagree with recomputation, and every window that paces robot motion advances on the simulated clock, with validation rejecting any stage that ran less simulated time than it commanded. Fourth, robot failures are never retried or excluded; a trial is retried, at most twice, only when the software stack itself fails (it never becomes ready, a process dies, or the clock jumps), under runner rules, fixed before the confirmatory design, that also allow retries after a mission began, which the written plan did not. \withresults{Of \resLaunchAttempts{} launch attempts, \resInfraAttempts{} were lost this way (\resInfraBeforeMission{} before and \resInfraDuringMission{} during a mission); \resInfraFailures{} trials ended as infrastructure failures, and the \resInfraDuringThenCompleted{} that completed after a mid-mission retry was not \FULL's and lies outside both declared contrasts.}{} Finally, every number in this paper is generated from checksummed raw records by an analysis that refuses incomplete blocks, unpaired seeds, and mixed commit, configuration, or design hashes; the raw records are retained as compressed archives beside committed audits with per-record and campaign digests, so every figure can be recomputed from the records it came from.

\section{Results}
\label{sec:results}
\IfFileExists{results_table_methods.tex}{\begin{table}[t]
\centering
\caption{Mission outcomes by planner, 720 missions on 60 layouts.}
\label{tab:methods_results}
\setlength{\tabcolsep}{4pt}
\begin{tabular*}{\columnwidth}{@{\extracolsep{\fill}}lrrrrrr@{}}
\toprule
Method & Completed & 95\% CI & Time (s) & Work (J) & Contact & Loss \\
\midrule
\textsf{Route-first} & 15/180 & [0.02, 0.15] & 286.1 & 43 & 0 & 0 \\
\textsf{Geometry} & 45/180 & [0.15, 0.37] & 262.1 & 239 & 45 & 14 \\
\textsf{Feasibility} & 90/180 & [0.42, 0.60] & 227.1 & 313 & 0 & 0 \\
\textsf{Full} & 167/180 & [0.86, 0.98] & 183.4 & 495 & 0 & 0 \\
\bottomrule
\end{tabular*}
\par\vspace{2pt}
\parbox{\columnwidth}{\footnotesize\raggedright 95\% CI: completion rate, resampling whole layouts within family. Time: deadline-penalized time, failures scored at 300\,s. Work: mechanical work. Contact, Loss: missions with evaluator-inferred contact or localization loss.}
\end{table}
}{}
\IfFileExists{results_table_secondary.tex}{\begin{table}[t]
\centering
\caption{Secondary measures by planner, with their denominators.}
\label{tab:secondary}
\setlength{\tabcolsep}{3pt}
\begin{tabular*}{\columnwidth}{@{\extracolsep{\fill}}lrrrrrr@{}}
\toprule
 & & & & & \multicolumn{2}{c@{}}{Placement (m)} \\
\cmidrule(l){6-7}
Method & Infra. & Contact & Loss & Trans. & median & max \\
\midrule
\textsf{Route-first} & 4/184 & 0/180 & 0/180 & 0/30 & 0.011 & 0.035 \\
\textsf{Geometry} & 6/186 & 45/180 & 14/180 & 90/225 & 0.021 & 0.053 \\
\textsf{Feasibility} & 1/181 & 0/180 & 0/180 & 90/270 & 0.018 & 0.052 \\
\textsf{Full} & 1/181 & 0/180 & 0/180 & 0/336 & 0.018 & 0.055 \\
\bottomrule
\end{tabular*}
\par\vspace{2pt}
\parbox{\columnwidth}{\footnotesize\raggedright Infra.: launch attempts lost to infrastructure (not mission outcomes). Contact, Loss: trials with evaluator contact or localization loss. Trans.: transitions that failed. Placement: evaluator-truth distance of the core from the planned site (nominal target 0.03\,m).}
\end{table}
}{}
\IfFileExists{failure_table.tex}{\begin{table}[t]
\centering
\caption{Terminal status by method in manipulated layouts (45 trials per cell), each status naming the earliest evaluator cause, and completion in the neutral controls. Descriptive counts; no test.}
\label{tab:failures}
\setlength{\tabcolsep}{4pt}
\begin{tabular*}{\columnwidth}{@{\extracolsep{\fill}}lrrrr@{}}
\toprule
 & \textsf{Route-first} & \textsf{Geometry} & \textsf{Feasibility} & \textsf{Full} \\
\midrule
\multicolumn{5}{@{}l}{\emph{Reconfiguration workspace}} \\
\quad Completed & 9 & 0 & 45 & 45 \\
\quad Planning failure & 36 & 0 & 0 & 0 \\
\quad Contact & 0 & 45 & 0 & 0 \\
\quad Docking refused & 0 & 0 & 0 & 0 \\
\midrule
\multicolumn{5}{@{}l}{\emph{Docking observability}} \\
\quad Completed & 0 & 0 & 0 & 42 \\
\quad Planning failure & 45 & 0 & 0 & 3 \\
\quad Contact & 0 & 0 & 0 & 0 \\
\quad Docking refused & 0 & 45 & 45 & 0 \\
\midrule
\multicolumn{5}{@{}l}{\emph{Combined constraints}} \\
\quad Completed & 0 & 0 & 0 & 35 \\
\quad Planning failure & 45 & 0 & 0 & 9 \\
\quad Contact & 0 & 0 & 0 & 0 \\
\quad Docking refused & 0 & 45 & 45 & 0 \\
\quad Other & 0 & 0 & 0 & 1 \\
\midrule
Neutral controls completed & 6/45 & 45/45 & 45/45 & 45/45 \\
\bottomrule
\end{tabular*}
\end{table}
\newcommand{\resTrialsRouteFirstWorkspace}{45}
\newcommand{\resTaxRouteFirstWorkspaceCompleted}{9}
\newcommand{\resTaxRouteFirstWorkspacePlanning}{36}
\newcommand{\resTaxRouteFirstWorkspaceContact}{0}
\newcommand{\resTaxRouteFirstWorkspaceDocking}{0}
\newcommand{\resTaxRouteFirstWorkspaceLocalization}{0}
\newcommand{\resTaxRouteFirstWorkspaceOther}{0}
\newcommand{\resTrialsRouteFirstDocking}{45}
\newcommand{\resTaxRouteFirstDockingCompleted}{0}
\newcommand{\resTaxRouteFirstDockingPlanning}{45}
\newcommand{\resTaxRouteFirstDockingContact}{0}
\newcommand{\resTaxRouteFirstDockingDocking}{0}
\newcommand{\resTaxRouteFirstDockingLocalization}{0}
\newcommand{\resTaxRouteFirstDockingOther}{0}
\newcommand{\resTrialsRouteFirstCombined}{45}
\newcommand{\resTaxRouteFirstCombinedCompleted}{0}
\newcommand{\resTaxRouteFirstCombinedPlanning}{45}
\newcommand{\resTaxRouteFirstCombinedContact}{0}
\newcommand{\resTaxRouteFirstCombinedDocking}{0}
\newcommand{\resTaxRouteFirstCombinedLocalization}{0}
\newcommand{\resTaxRouteFirstCombinedOther}{0}
\newcommand{\resTrialsRouteFirstNeutral}{45}
\newcommand{\resTaxRouteFirstNeutralCompleted}{6}
\newcommand{\resTaxRouteFirstNeutralPlanning}{39}
\newcommand{\resTaxRouteFirstNeutralContact}{0}
\newcommand{\resTaxRouteFirstNeutralDocking}{0}
\newcommand{\resTaxRouteFirstNeutralLocalization}{0}
\newcommand{\resTaxRouteFirstNeutralOther}{0}
\newcommand{\resTrialsGeometryWorkspace}{45}
\newcommand{\resTaxGeometryWorkspaceCompleted}{0}
\newcommand{\resTaxGeometryWorkspacePlanning}{0}
\newcommand{\resTaxGeometryWorkspaceContact}{45}
\newcommand{\resTaxGeometryWorkspaceDocking}{0}
\newcommand{\resTaxGeometryWorkspaceLocalization}{0}
\newcommand{\resTaxGeometryWorkspaceOther}{0}
\newcommand{\resTrialsGeometryDocking}{45}
\newcommand{\resTaxGeometryDockingCompleted}{0}
\newcommand{\resTaxGeometryDockingPlanning}{0}
\newcommand{\resTaxGeometryDockingContact}{0}
\newcommand{\resTaxGeometryDockingDocking}{45}
\newcommand{\resTaxGeometryDockingLocalization}{0}
\newcommand{\resTaxGeometryDockingOther}{0}
\newcommand{\resTrialsGeometryCombined}{45}
\newcommand{\resTaxGeometryCombinedCompleted}{0}
\newcommand{\resTaxGeometryCombinedPlanning}{0}
\newcommand{\resTaxGeometryCombinedContact}{0}
\newcommand{\resTaxGeometryCombinedDocking}{45}
\newcommand{\resTaxGeometryCombinedLocalization}{0}
\newcommand{\resTaxGeometryCombinedOther}{0}
\newcommand{\resTrialsGeometryNeutral}{45}
\newcommand{\resTaxGeometryNeutralCompleted}{45}
\newcommand{\resTaxGeometryNeutralPlanning}{0}
\newcommand{\resTaxGeometryNeutralContact}{0}
\newcommand{\resTaxGeometryNeutralDocking}{0}
\newcommand{\resTaxGeometryNeutralLocalization}{0}
\newcommand{\resTaxGeometryNeutralOther}{0}
\newcommand{\resTrialsFeasibilityWorkspace}{45}
\newcommand{\resTaxFeasibilityWorkspaceCompleted}{45}
\newcommand{\resTaxFeasibilityWorkspacePlanning}{0}
\newcommand{\resTaxFeasibilityWorkspaceContact}{0}
\newcommand{\resTaxFeasibilityWorkspaceDocking}{0}
\newcommand{\resTaxFeasibilityWorkspaceLocalization}{0}
\newcommand{\resTaxFeasibilityWorkspaceOther}{0}
\newcommand{\resTrialsFeasibilityDocking}{45}
\newcommand{\resTaxFeasibilityDockingCompleted}{0}
\newcommand{\resTaxFeasibilityDockingPlanning}{0}
\newcommand{\resTaxFeasibilityDockingContact}{0}
\newcommand{\resTaxFeasibilityDockingDocking}{45}
\newcommand{\resTaxFeasibilityDockingLocalization}{0}
\newcommand{\resTaxFeasibilityDockingOther}{0}
\newcommand{\resTrialsFeasibilityCombined}{45}
\newcommand{\resTaxFeasibilityCombinedCompleted}{0}
\newcommand{\resTaxFeasibilityCombinedPlanning}{0}
\newcommand{\resTaxFeasibilityCombinedContact}{0}
\newcommand{\resTaxFeasibilityCombinedDocking}{45}
\newcommand{\resTaxFeasibilityCombinedLocalization}{0}
\newcommand{\resTaxFeasibilityCombinedOther}{0}
\newcommand{\resTrialsFeasibilityNeutral}{45}
\newcommand{\resTaxFeasibilityNeutralCompleted}{45}
\newcommand{\resTaxFeasibilityNeutralPlanning}{0}
\newcommand{\resTaxFeasibilityNeutralContact}{0}
\newcommand{\resTaxFeasibilityNeutralDocking}{0}
\newcommand{\resTaxFeasibilityNeutralLocalization}{0}
\newcommand{\resTaxFeasibilityNeutralOther}{0}
\newcommand{\resTrialsSensingWorkspace}{45}
\newcommand{\resTaxSensingWorkspaceCompleted}{45}
\newcommand{\resTaxSensingWorkspacePlanning}{0}
\newcommand{\resTaxSensingWorkspaceContact}{0}
\newcommand{\resTaxSensingWorkspaceDocking}{0}
\newcommand{\resTaxSensingWorkspaceLocalization}{0}
\newcommand{\resTaxSensingWorkspaceOther}{0}
\newcommand{\resTrialsSensingDocking}{45}
\newcommand{\resTaxSensingDockingCompleted}{42}
\newcommand{\resTaxSensingDockingPlanning}{3}
\newcommand{\resTaxSensingDockingContact}{0}
\newcommand{\resTaxSensingDockingDocking}{0}
\newcommand{\resTaxSensingDockingLocalization}{0}
\newcommand{\resTaxSensingDockingOther}{0}
\newcommand{\resTrialsSensingCombined}{45}
\newcommand{\resTaxSensingCombinedCompleted}{35}
\newcommand{\resTaxSensingCombinedPlanning}{9}
\newcommand{\resTaxSensingCombinedContact}{0}
\newcommand{\resTaxSensingCombinedDocking}{0}
\newcommand{\resTaxSensingCombinedLocalization}{0}
\newcommand{\resTaxSensingCombinedOther}{1}
\newcommand{\resTrialsSensingNeutral}{45}
\newcommand{\resTaxSensingNeutralCompleted}{45}
\newcommand{\resTaxSensingNeutralPlanning}{0}
\newcommand{\resTaxSensingNeutralContact}{0}
\newcommand{\resTaxSensingNeutralDocking}{0}
\newcommand{\resTaxSensingNeutralLocalization}{0}
\newcommand{\resTaxSensingNeutralOther}{0}
}{}
\iffig{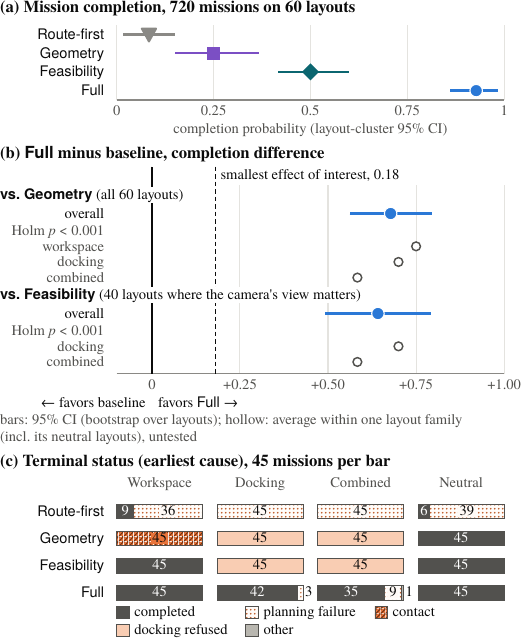}{%
\begin{figure}[t]
  \centering
  \includegraphics[width=\columnwidth]{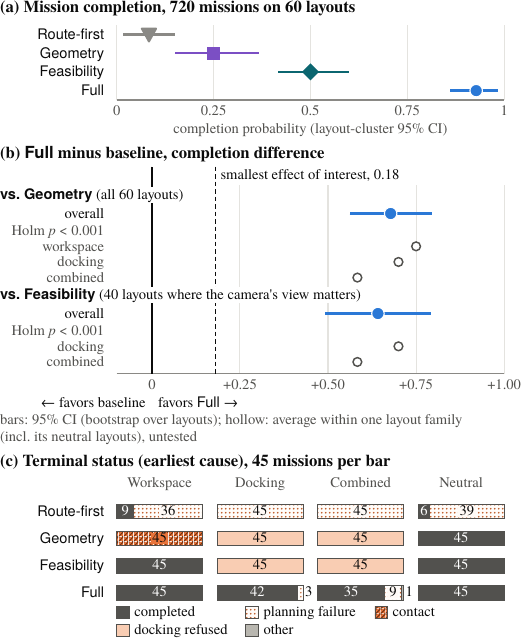}
  \caption{\FULL{} completes most missions, and each baseline fails in the way its skipped checks predict. (a) Completion rate by planner with 95\% intervals (resampling whole layouts). (b) \FULL's gain over each baseline, with each comparison's layouts named; both intervals lie right of the dashed 0.18 smallest gain worth claiming. Hollow points are averages within one layout family, shown without tests. (c) How every mission ended, by its earliest cause, per planner and family.}
  \label{fig:results}
\end{figure}}

\subsection{\FULL{} completes by far the most missions}
\withresults{\FULL{} completed \resCompletedSensing{} of its \resTrialsSensing{} missions (a completion rate of \resRateSensing), against \resCompletedFeasibility{} for \FEAS{} (\resRateFeasibility), \resCompletedGeometry{} for \GEO{} (\resRateGeometry), and \resCompletedRouteFirst{} for \RF{} (\resRateRouteFirst; Table~\ref{tab:methods_results}, Fig.~\ref{fig:results}a). In the two comparisons declared in advance (Eq.~\ref{eq:estimand}; Holm-adjusted), over all \resLayoutsVsGeometry{} layouts \FULL{} raised the completion rate over \GEO{} by \resDeltaVsGeometry{} (95\% CI [\resCILowVsGeometry, \resCIHighVsGeometry], \resHolmPVsGeometry): \resClaimVsGeometry. Over the \resLayoutsVsFeasibility{} layouts where the camera's view matters, \FULL{} raised it over \FEAS{} by \resDeltaVsFeasibility{} (95\% CI [\resCILowVsFeasibility, \resCIHighVsFeasibility], \resHolmPVsFeasibility): \resClaimVsFeasibility. Both intervals lie entirely above the 0.18 gain fixed in advance as the smallest worth claiming (Fig.~\ref{fig:results}b, dashed). The gain holds in every family: against \GEO{} it averages \resFamilyVsGeometryWorkspace{} in reconfiguration-workspace, \resFamilyVsGeometryDocking{} in docking-observability, and \resFamilyVsGeometryCombined{} in combined-constraint layouts (descriptive, untested). Both raw $p$ values sit at the floor $1/(N+1)$ for $N = \text{\resMCDrawsVsGeometry}$ (Monte Carlo SE \resMCSEVsGeometry). Because both contrasts are established, the declared rules license the full claim: in this layout population, conditioning the transition site on 3D feasibility and predicted docking observability improves completion over geometry-only planning across all families, and the observability stage alone improves on feasibility-only planning in the sensing families.

Deadline-penalized time differs by \resTimeDeltaVsGeometry\,s (95\% CI [\resTimeCILowVsGeometry, \resTimeCIHighVsGeometry]) against \GEO{} and \resTimeDeltaVsFeasibility\,s ([\resTimeCILowVsFeasibility, \resTimeCIHighVsFeasibility]) against \FEAS{} (negative favors \FULL). The hierarchical sensitivity model is uninformative here: neither point fit converged (the planner coefficient reaches its bound) and only \resHierConvergedVsGeometry{} and \resHierConvergedVsFeasibility{} of \resHierRequestedVsGeometry{} bootstrap refits did, because in most manipulated layouts every baseline mission fails and every \FULL{} mission completes; by the declared rules it changes no claim. Executed routes or sites differed from \FULL's in a fraction \resDisagreeGeometry{} of the \resDisagreeBlocksGeometry{} paired blocks that \FULL{} planned for \GEO{} and \resDisagreeFeasibility{} for \FEAS, neutral controls included.}{\pending{confirmatory data}}

\subsection{Each baseline fails through the check it skips}
\withresults{\ifdefined\resMechGeomCount Failures follow the predictions of Fig.~\ref{fig:modes} (Fig.~\ref{fig:results}c, earliest cause): \GEO{} ends in contact where a raised shelf crowds the staging area and at refused docks where the station's view matters; \FEAS{} ends at refused docks only where the station's view matters. \GEO{} and \FEAS{} had \taxsum{Geometry}{Planning} and \taxsum{Feasibility}{Planning} planning failures; every failure of theirs happened in execution. In the reconfiguration-workspace layouts, \resMechGeomCount{} of the \resMechGeomFailures{} failures of \GEO{} had contact as their earliest cause (exceptions: \resMechGeomExceptionList). In the sensing families, \resMechFeasCount{} of the \resMechFeasFailures{} failures of \FEAS{} were refused docks at a planned site that the station is predicted not to see, recomputed per record from the logged site and heading (exceptions: \resMechFeasExceptionList). Applied after the outcomes were read, outside the declared rule, the same test finds \resMechGeomSensCount{} of \GEO's \resMechGeomSensFailures{} sensing-family failures refused at such a site. \GEO, \FEAS, and \FULL{} completed \resTaxGeometryNeutralCompleted, \resTaxFeasibilityNeutralCompleted, and \resTaxSensingNeutralCompleted{} of \resTrialsSensingNeutral{} neutral-control missions, so the shared execution stack does not explain the gap.

\FULL{} instead pays in planning: \taxsum{Sensing}{Planning} of its \the\numexpr\resTrialsSensing-\resCompletedSensing\relax{} failures are missions it could not plan, in the layouts the manipulation check flagged in advance, and \taxsum{Sensing}{Other} ended in a controller failure. None of its \resTransitionsBegunSensing{} transitions failed, against \resTransitionFailuresGeometry{} of \resTransitionsBegunGeometry{} for \GEO{} and \resTransitionFailuresFeasibility{} of \resTransitionsBegunFeasibility{} for \FEAS{} (Table~\ref{tab:secondary}). \RF{} could not plan \taxsum{RouteFirst}{Planning} of its \resTrialsRouteFirst{} missions.\else\pending{mechanism counts}\fi}{\pending{confirmatory data}}

\subsection{Cost and placement}
\withresults{The full test costs time, not missions. Mean planning latency is \resLatencyGeometry, \resLatencyFeasibility, and \resLatencySensing\,s for \GEO, \FEAS, and \FULL{} (\resExpandedGeometry, \resExpandedFeasibility, and \resExpandedSensing{} states expanded). It is host wall time summed over replans while the simulation runs on, so it counts against the deadline; no \FULL{} mission timed out. The robot's core began its transitions a median \resPlacementMedianSensing\,m (maximum \resPlacementMaxSensing\,m) from \FULL's planned site, against the nominal \resNominalSiteTolerance\,m; \resPlacementsBeyondSensing{} of \resPlacementsSensing{} placements exceeded it.}{\pending{confirmatory data}}

\section{How Often Do the Skipped Checks Matter?}
\label{sec:prevalence}
How often does a skipped check \emph{bind} (the full test rejects the site a baseline chose) where nothing is built to make it? Three exploratory, planner-only studies, each declared before its sample, ask. The first two re-test each baseline's chosen site under the full test, so they count planner decisions, not robot failures.

\iffig{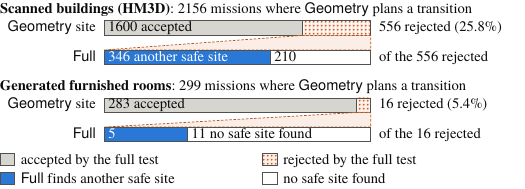}{%
\begin{figure}[t]
  \centering
  \includegraphics[width=\columnwidth]{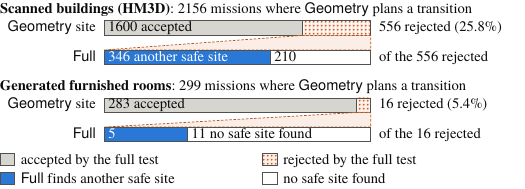}
  \caption{In scanned real buildings, about one geometry-only site in four fails the camera check; \FULL{} usually finds another. Top bar of each pair: missions where \GEO{} plans a transition, split by whether the full test accepts its site; bottom bar: the rejected missions, split by whether \FULL{} finds another safe site. Every rejection fails the camera (observability) check. Exploratory, planner-only; stations placed by a fixed rule.}
  \label{fig:real}
\end{figure}}

\withreal{The first study (Fig.~\ref{fig:real}) uses all \realBuildings{} scanned homes, offices, and shops of the Habitat-Matterport 3D dataset (HM3D)~\cite{ramakrishnan2021hm3d}.\footnote{Used for non-commercial academic research under the Matterport End User License Agreement for Academic Use of Model Data, \url{https://matterport.com/legal/matterport-end-user-license-agreement-academic-use-model-data}.} Scanned geometry 0.05--0.14\,m above the floor is mapped, and anything higher over scanned floor, such as a bed frame, is a raised obstacle. Each building yields up to three missions the compact body cannot complete alone, each with a station placed by rule within 3\,m of the passage that forces the change. In the first mission of each of the \realWithMission{} buildings that yield one, the full test rejects \GEO's site in \realGeomFirstRejected{} of \realGeomFirstSited{} (\realGeomFirstPct, Wilson 95\% interval \realGeomFirstCI; over all \realGeomAllSited{} missions, \realGeomAllPct, building bootstrap \realGeomAllCI). The failing stages are \realGeomStages{}; \FEAS's sites fail at the same rates (stages: \realFeasStages). Where \GEO's site fails, \FULL{} still finds another admissible site in \realGeomTreatPlans{} missions and cannot plan in \realTreatUnplanned. (First missions count only the \realGeomFirstSited{} buildings where \GEO{} plans a transition; a site can fail several checks.) Processing failed for \realErrors{} buildings, and \realNoTransition{} of the \realMissions{} drawn missions needed no transition and, as declared, are not counted.}{\pending{real-buildings rates}}

\withprevalence{The second draws \prevLayouts{} rooms from the confirmatory arena generator with randomly placed wall-backed tall and raised furniture and a randomly placed station. The full test rejects \GEO's site in \prevGeomRejected{} of the \prevGeomSited{} rooms where it plans a transition (\prevGeomPct, Wilson \prevGeomCI; stage: \prevGeomStages), with the same counts for \FEAS. Where \GEO's site fails, \FULL{} finds another admissible site in only \prevGeomTreatPlans{} of the \prevGeomRejected{} rooms, and it cannot plan \prevTreatUnplanned{} of all \prevLayouts.}{\pending{prevalence rates}}

A skipped check thus bound more often in scanned buildings than in generated rooms, whose station rules differ, and almost only at the observability check; unscanned floor counts as occupied, so raised-obstacle counts are lower bounds.

A third exploratory study tests a stronger \RF{} that penalizes cells near each failed route and replans, up to \withretry{\retryK}{$K$} times. \withretry{On the \retryLayouts{} confirmatory layouts it plans \retryPlannedK{}, against \FULL's \retryTreatPlanned; where both plan, it uses \FULL's site in \retrySameSite{} of \retryBoth{} at a median cost ratio of \retryCostMedian. Replanning thus mostly recovers \FULL's site where it plans at all, but in \the\numexpr\retryTreatPlanned-\retryBoth\relax{} layouts that \FULL{} plans, none of its \retryK{} routes admits a transition.}{\pending{route-first retry counts}}

\section{Discussion}
\label{sec:discussion}
The prior planners cited here do not check whether the physical change will succeed at the chosen site~\cite{le2018htetro,jing2016smores,daudelin2018perception,yoshida2002reconfig,liu2019distributed}. \GEO{} encodes that abstraction, admitting a change wherever the new body fits, on the same search, controllers, and robot as \FULL, and executing it is costly: \withresults{\GEO{} completed \resCompletedGeometry{} of \resTrialsGeometry{} missions where \FULL{} completed \resCompletedSensing,}{} and every \GEO{} failure in the reconfiguration-workspace layouts began with a collision its test could not foresee. \FEAS, which adds the 3D checks, recorded no contact, and \FULL, which adds the camera check, no refused dock.

The checks are cheap enough to plan with: \FULL{} expanded a similar number of states to \GEO, never timed out, and \resTransitionFailuresSensing{} of its \resTransitionsBegunSensing{} transitions failed once begun. Choosing \emph{where} to change shape is therefore a planning decision with a large effect on completion in this simulated layout population, and exploratory, planner-only studies find the camera check binding in real floor plans too (Sec.~\ref{sec:prevalence}).

\section{Limitations}
\label{sec:limitations}

All missions ran in Gazebo with noise-free odometry. Connector capture and latches are idealized, and contact is inferred geometrically from poses against declared geometry within 1.0\,m of a known obstacle, not from a physics contact sensor. The scope is narrow: two bodies and one transition pair, executed missions only in generated one-door rooms, and real buildings at planner level only. Transfer to hardware is the most important open question.

Docking observability depends on infrastructure: the sensing contrast is realized through an external station and an elevated screen, and the results make no claim about onboard sensing. Its prediction and measurement share one geometric rule, so their agreement tests placement, not the rule.

The ladder isolates only the transition test; no external system and no geometry-only planner with a 3D costmap were run. A refused dock ends every planner's mission fail-closed, that is, stopped safely rather than continued. Because \FEAS's refused docks follow from the visibility rule that the planner and the station share, the strongest omitted baseline is one that moves to another site after a refused dock; it is untested. The verification maneuver's check likewise shares the executor's commanded motions. The 0.07\,m sweep inflation also covers less than the 0.10\,m localization error the robot has reached, which is why we report measured placement.

\section{Conclusion}
\withresults{Where a modular robot can change shape is a property of the site: it must admit the module motions, the verification maneuver, and a pose estimate good enough to dock. Planning route, body, and site jointly under all four checks raised completion by \resDeltaVsGeometry{} over geometry-only planning and, where the camera's view matters, by \resDeltaVsFeasibility{} over feasibility-only planning, each at least the smallest effect of interest, in a simulation study fixed in advance; in scanned real buildings (exploratory and planner-only, station placed by rule), a geometry-only site fails the full test in \withreal{\realGeomFirstPct}{a quarter} of first missions. A robot that must change shape to pass should plan where it changes.}{\pending{conclusion}}

\end{document}